\RequirePackage[T1,OT1]{fontenc}
\documentclass[letterpaper,10pt,journal]{IEEEtran}
\usepackage{amsmath,amsfonts,amssymb}
\usepackage{textcomp}
\ifdefined\XeTeXversion
  \catcode"2019=\active
  \def’{\textquoteright}
\fi
\usepackage[nocompress]{cite}
\usepackage{graphicx}
\usepackage{array}
\usepackage{stfloats}
\usepackage[hidelinks,bookmarksnumbered,unicode]{hyperref}
\hypersetup{pdfauthor={Yanchong Xue, Wanting Zhang, Lingtao Yu, Guochao Zhang},
  pdftitle={Active Endoscope Control for Bimanual Handover: Action Feasibility and Lower Bounds on Motion}}
\newcounter{lemma}
\newcounter{theorem}
\newcounter{proposition}
\newcounter{corollary}
\newcounter{procedure}
\newcommand{\StepLine}[2]{\par\noindent\hangindent=\ifnum#1=5 4.5em\else 3.2em\fi\hangafter=1\makebox[1.1em][r]{\footnotesize\bfseries #1}\hspace{.5em}#2\par}
\newcommand{\DataLine}[2]{\par\noindent\hangindent=3.5em\hangafter=1\makebox[3.5em][l]{\bfseries#1}#2\par}
\newcommand{\SubmissionNotice}{%
  \parbox[b]{\textwidth}{\centering\normalfont\footnotesize\itshape
  This work has been submitted to the IEEE for possible publication.\\
  Copyright may be transferred without notice, after which this version may no longer be accessible.}}
\makeatletter
\def\ps@preprintfirst{\def\@oddhead{\raisebox{0pt}[\headheight][0pt]{\SubmissionNotice}}\let\@evenhead\@oddhead
  \let\@oddfoot\@empty\let\@evenfoot\@empty}
\makeatother
\begin{document}
\title{Active Endoscope Control for Bimanual Handover:\\
Action Feasibility and Lower Bounds on Motion}
\author{Yanchong~Xue\textsuperscript{1}, Wanting~Zhang\textsuperscript{1}, Lingtao~Yu\textsuperscript{1,*}, and Guochao~Zhang\textsuperscript{2}}
\makeatletter
\twocolumn[{\vbox to 96pt{\hsize=\textwidth
  \centering
  {\fontsize{18}{23}\selectfont\@title\par}
  \vskip 6pt
  {\sublargesize \@author\par}
  \vskip 4pt
  {\small \textsuperscript{1}\,College of Mechanical and Electrical Engineering, Harbin Engineering University, Harbin 150001, China\\
\textsuperscript{2}\,Department of Thoracic Surgery I, Hainan Cancer Hospital, Haikou 570312, China\\
\textsuperscript{*}\,Corresponding author: \href{mailto:yulingtaohrbeu@163.com}{yulingtaohrbeu@163.com}\par}
  \vfil
}}]
\makeatother
\thispagestyle{preprintfirst}
\begin{abstract}
In bimanual handover, a robot may have to move the endoscope before it can tell whether the current view suffices for gripper closure. Using jaw and object geometry, we test for a common gripper correction across all states consistent with the images. Two states can yield identical observation histories at a fixed view yet require incompatible corrections. To complete every handover, a causal policy must move in all cases still indistinguishable from such a pair at the last opportunity to change views. Summing their shortest admissible moves gives a lower bound on total angular travel. Closed-loop simulations covered four handover tasks involving rings, straight needles, sphere clusters, and curved needles. In one curved-needle layout, each of nine fixed views left a conflicting pair among 18 constructed handovers. To avoid an infeasible command, any fixed-view policy must withhold correction in both cases, leaving at most 16 successes. Our policy completed all 18 with at most one move per handover. With a 410-ms correction deadline, it attained the 2.70\textdegree{} bound. Extending the deadline to 440~ms let the controller wait for the first image. From the same starting view, the bound fell to 0.30\textdegree{}, and our policy traveled 0.662\textdegree{}.%
\end{abstract}
\begingroup
\renewcommand{\abstractname}{Note to Practitioners}
\begin{abstract}
Even with both grippers in view, the receiving jaws can leave too wide a gap around the needle. Use the available joint readings and images to narrow the range of possible jaw openings. If one correction meets the grasp tolerances throughout that range, the endoscope can stay in place. Otherwise, work backward from when the correction must take effect to find the latest time to move. Allow time to transmit the move command, reposition and settle the endoscope, obtain a usable image, and transmit the correction. The first image can save a move if it arrives by then. When waiting would rule out an essential new view, start moving before the first image arrives. If the possible openings still require incompatible corrections, leave the needle with the donor gripper. To transfer this procedure from calibrated simulations to hardware, measure jaw opening errors, image delays and settling times. With tolerances set for each part, these checks could guide camera motion during precision parts transfer.%
\end{abstract}
\endgroup

\section{Introduction}

\begin{figure}[!t]
\centering
\includegraphics{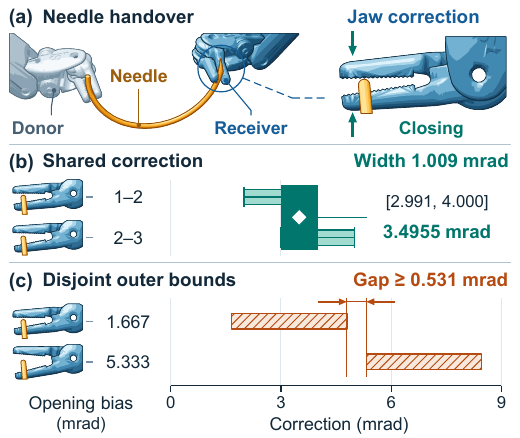}
\caption{(a) A positive correction narrows the jaw opening. Panels (b) and (c) show separate handovers at curved-needle layout~S0. At calibrated view~0, the solid bands of sufficient corrections overlap at the diamond. At view~4, the hatched outer bounds are disjoint. The sketches magnify opening bias 20\ensuremath{\times} and leave the correction axis unscaled.}\label{FigHandover}
\end{figure}

\IEEEPARstart{A}{} \looseness=-1 donor gripper holds a curved needle steady as the receiver prepares to close its jaws~\cite{Ref1},~\cite{Ref2} [Fig.~\ref{FigHandover}(a)]. The receiver can make one correction for the opening bias, each jaw's deviation from its nominal angle. In Fig.~\ref{FigHandover}(b), two bias intervals fit the images. The white diamond marks a 3.4955-mrad correction that satisfies the grasp constraints throughout both intervals. In a separate handover [Fig.~\ref{FigHandover}(c)], two biases yield identical images, yet even the outer bounds on their feasible corrections are disjoint. Which differences in jaw opening must the controller resolve before it can authorize closure?

Endoscope controllers can use the task phase~\cite{Ref3} to track one instrument tip or the midpoint between two tips \cite{Ref4}. Predictive control can account for modeling and measurement errors when enforcing visibility constraints \cite{Ref5}. In active grasping, a robot can decide from its current scene reconstruction whether to grasp or acquire another view \cite{Ref6},~\cite{Ref7}. Here, the object, handover phase, and gripper roles are known. Following Javdani et al. \cite{Ref8}, we associate each correction with the region of states in which it meets the grasp constraints. These decision regions can overlap~\cite{Ref9}. The receiver can close whenever one region covers all states consistent with the observations. To establish a fixed-view limit, we seek two states with identical observation histories and no shared correction.

Consider a third handover at the same view as the pair in Fig.~\ref{FigHandover}(c). The first image distinguishes this case from the pair, and the original view suffices for closure. To meet the correction deadline after a change of view, the controller must allow for motion and settling, image processing, and command transmission~\cite{Ref10},~\cite{Ref11}. We call the latest time to request such a move the last useful start. If the first image is still pending at that instant, all three cases may share the same history. A causal policy that completes all three must then commit to the same move in each. The controller may thus move in the third handover even though the original images suffice to choose the correction. How much angular travel is unavoidable if every handover must succeed?

We establish two results for active endoscope control under a correction deadline.

\begin{enumerate}
\item \textit{Action feasibility.} We derive inner and outer bounds on feasible corrections from jaw and object geometry. For a prescribed sequence of views, we characterize when two bias intervals can explain the same images under persistent registration offsets and fixed regions of pixel corruption. Pairs with identical observation histories and incompatible corrections yield an upper bound on the number of handovers any fixed-view policy can complete.

\item \textit{Lower bounds on motion.} At the last useful start, we identify every case still indistinguishable from a conflicting pair. Summing the shortest admissible moves over these cases gives a lower bound on the total angular travel required to complete all handovers. We develop a causal policy that repositions the endoscope at most once per handover. For two successive ring transfers, we bound mean travel when feedback permits one trajectory revision.
\end{enumerate}

We apply the same feasibility criterion to four handover tasks that require either gripper translation or a change in jaw opening (Fig.~\ref{FigPlatform}). Our closed-loop simulations test the bounds across views and deadlines. We render images at measured endoscope poses and check grasp geometry at first closure and throughout settling.

\section{Related Work}

During the bimanual phase of a ring transfer, Chen et al.~\cite{Ref4} vary the image scale with the separation between instrument tips. Laparoscope controllers can maintain a remote center of motion while adjusting the field of view~\cite{Ref12},~\cite{Ref13},~\cite{Ref14} or adapt visibility margins to prediction uncertainty~\cite{Ref5}. In orthopedic navigation, a robot repositions an optical tracker before an obstacle occludes its targets~\cite{Ref15},~\cite{Ref16}. Even with both grippers visible, the clearance between each receiving jaw and the needle can remain uncertain~\cite{Ref17},~\cite{Ref18}. We seek the corrections that meet the grasp constraints at first closure for every jaw opening consistent with the images.

As a robot aligns a peg with a hole, contact forces help it estimate their relative position~\cite{Ref19},~\cite{Ref20}. In clutter, past observations guide view selection~\cite{Ref21} and depth completion for grasping~\cite{Ref22}. Breyer et al.~\cite{Ref6} use a moving average of predicted grasp quality to decide when to stop acquiring views. For overlapping decision regions, Javdani et al.~\cite{Ref8} encode conflicts among hypotheses as hyperedges and rank tests by the expected reduction in hyperedge weight. In handover, jaw and object geometry bound the corrections feasible in each state. Intersecting inner intervals certify a common correction, whereas disjoint outer bounds identify pairs that require different commands. We test whether two such states can yield identical images with each state's registration offset and corrupted region fixed across frames. If their full observation histories coincide, a fixed-view policy can complete at most one handover in the pair.

Active model discrimination uses adaptive partitions to select inputs as measurements arrive~\cite{Ref23} or output feedback to reduce overlap between reachable output sets~\cite{Ref24}. In handover, an image can arrive in time to guide closure yet too late to avert an endoscope move. To bound the travel required to complete every handover, we group cases by the information available at the last useful start. Studies of limited adaptivity bound the expected cost of probing items~\cite{Ref25} or visiting sensing locations~\cite{Ref26} when the order is chosen once per round. Across two ring transfers, we count a revision when feedback changes the trajectory, even if only the speed changes. Our lower bound on mean angular travel with one revision includes the approach and the motion between transfers.

\section{Handover Model and Information Constraints}

\subsection{Two-Arm Handover and Terminal Acceptance}

\begin{figure*}[!t]
\centering
\includegraphics{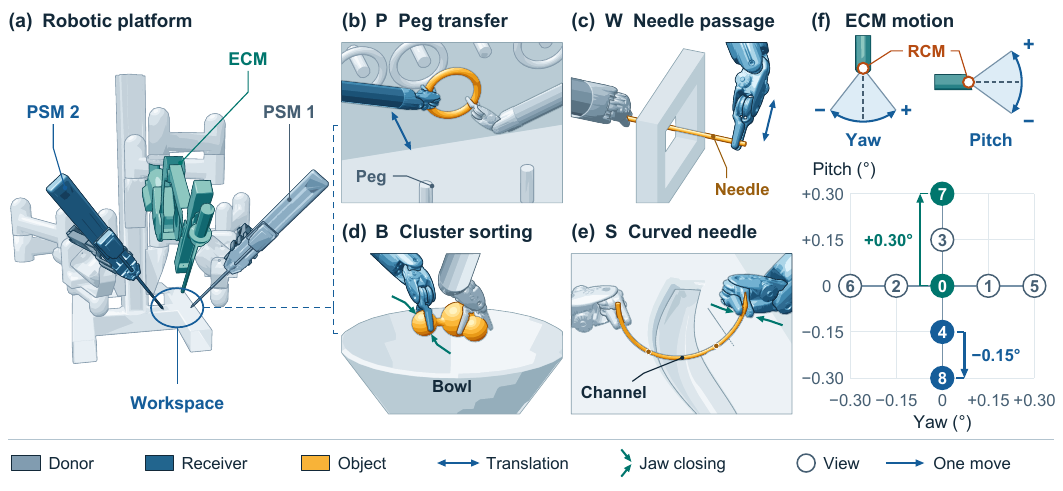}
\caption{Four simulated handover tasks and admissible endoscope motions. (a) Two manipulators flank the camera arm. (b)--(e) External views at different magnifications show translation (P, W) and jaw closure (B, S). Dots in (e) mark where the needle arc crosses the calibrated plane. (f) The sketches exaggerate rotations about the same remote center. The plot uses equal scales, with positive yaw to the right and positive pitch upward. Each arrow marks one move. Table~S1 reports results for all four tasks. Section~VI examines P and S in detail.}\label{FigPlatform}
\end{figure*}

Fig.~\ref{FigPlatform}(a) shows the two patient-side manipulators (PSMs) in our CoppeliaSim model of the da Vinci Research Kit (dVRK)~\cite{Ref27},~\cite{Ref28},~\cite{Ref29}. The object, handover phase, and gripper roles are given. In all four tasks, the donor holds the object fixed while the receiver makes at most one correction relative to its current configuration. In peg transfer (P)~\cite{Ref30},~\cite{Ref31} and straight-needle passage (W), the open gripper translates along its palm axis before closing [Fig.~\ref{FigPlatform}(b) and (c)]. In cluster sorting (B) and curved-needle handover (S)~\cite{Ref32}, both jaws rotate inward by the same angle [Fig.~\ref{FigPlatform}(d) and (e)]. Supplementary Video S1 shows the four simulated handovers from the endoscope’s perspective and illustrates how a change of view resolves action ambiguity in the curved-needle task.

Let $u$ denote the initial bias and $c$ the commanded correction, in millimeters for translation or radians per jaw for rotation. In S, positive $u$ widens the opening and positive $c$ narrows it. With execution error $\eta$ bounded by $s$, the residual $r$ and feasible correction set $\mathcal{A}\left(u\right)$ are
\begin{equation}
\label{EqResidual}
\begin{gathered}
  r=u-c+\eta ,\quad c\in \mathcal{C},\quad \left|\eta \right|\leq s, \\
  \mathcal{A}\left(u\right)=\left\{c\in \mathcal{C}\mid \left[u-c-s,u-c+s\right]\subseteq \mathcal{R}\right\}.
\end{gathered}
\end{equation}

In \eqref{EqResidual}, $\mathcal{C}$ is the command range and $\mathcal{R}$ the set of residuals accepted at first closure. A feasible command keeps the entire residual interval inside $\mathcal{R}$. For S, we check both jaw clearances, mean opening, needle position in the slot, and alignment of the palm's $y$-axis with the needle arc's radial direction (Fig.~S1). Local success requires a timely correction and a valid grasp from first closure through 20 settling ticks of 10~ms each. We score the rest of the task separately.

\subsection{Observations and Camera Motion}

The endoscopic camera manipulator (ECM) pivots about a remote center of motion (RCM)~\cite{Ref33}. We vary yaw and pitch at fixed insertion depth and roll [Fig.~\ref{FigPlatform}(f)]. Changing the view can reveal more about $u$ while leaving $\mathcal{A}\left(u\right)$ unchanged. The nine settled views, numbered 0--8, admit 36 directed moves. Once commanded, each 100-ms pulse runs to completion. At each 10-ms tick, the ECM must be able to brake to rest within its joint limits~\cite{Ref34} and the 0.60\textdegree{} local travel budget. The camera acquires images only at rest. Moving from view~0 to view~7, the ECM passes view~3 at nonzero speed and takes the next image at view~7.

At decision tick $t$, the history $H_{t}$ includes task data, calibration, past commands, ECM measurements, and the time, phase, and view of each exposure. Pixels enter $H_{t}$ upon delivery, before that tick's decision. The controller receives a 64~\ensuremath{\times}~64 crop with red, green, and blue (RGB) channels from each 360~\ensuremath{\times}~288 monocular frame. Allowing a one-pixel shift along each axis leaves a common 62~\ensuremath{\times}~62 interior for comparison with registered templates. The bias, actual receiver joint positions, and location of corrupted pixels remain unknown to the visual policy.

\subsection{Decisions, Cost, and Information}

Each world $\omega$ in a finite set $\mathit{\Omega}$ pairs a mechanical state with prescribed imaging disturbances. Repeated exposures at the same view and phase yield the same crop. A causal policy $\mu$ takes the same action in all worlds with history $H_{t}$~\cite{Ref35}. Fixed-view policies may wait for images and correct the receiver. Active policies can also move the ECM. A free preset lets either policy start at a common view $k$ chosen from calibration alone. Frames F1 and F2 capture successive phases at the initial view, with exposures ending at 0 and 50~ms, respectively. A visual correction requires delivery of F2 and must take effect by the deadline $D$. Withholding authorization leaves the object with the donor. An authorization is incorrect if the correction or first closure fails.

For a given $k$, we minimize the cost $J$ over policies that succeed in every world, including worlds of zero weight. In world $\omega$, we compute angular travel $L_{\omega}$ from the measured yaw--pitch vector $\boldsymbol{q}_{t}$ in degrees at successive control ticks.
\begin{equation}
\label{EqCost}
\begin{gathered}
  J\left(\mu ,k\right)=F_{k}+\sum\limits_{\omega \in \mathit{\Omega}} \pi_{\omega}L_{\omega}\left(\mu ,k\right), \\
  L_{\omega}\left(\mu ,k\right)=\sum\limits_{t} \left\Vert \boldsymbol{q}_{t+1}-\boldsymbol{q}_{t}\right\Vert_{2}.
\end{gathered}
\end{equation}

In \eqref{EqCost}, the weights $\pi_{\omega}$ are nonnegative and sum to one. The positioning cost $F_{k}$ is zero for a free preset or when the trajectory already includes the approach. The full pulse counts even if its image never affects the correction. To identify biases that can share a command, we bound $\mathcal{R}$ from inside and outside.

\section{Action Feasibility Under Visual Ambiguity}

\subsection{Feasible Corrections From Geometry}

\begin{figure}[!t]
\centering
\includegraphics{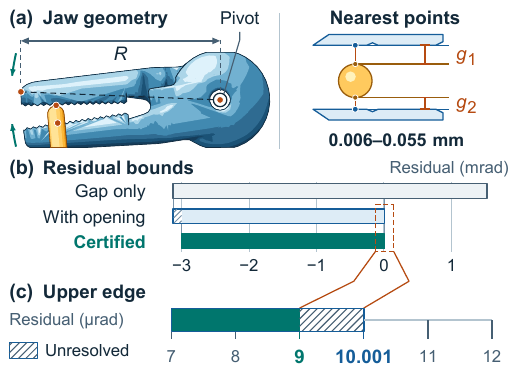}
\caption{Geometric bounds at S0. (a) Jaw--needle gaps $g_{1}$ and $g_{2}$ are magnified equally along the local normals. (b) The opening limit narrows the outer residual bound. (c) Hatching marks the unresolved interval from the certified endpoint at 9~\textmu{}rad to the outer endpoint near 10.001~\textmu{}rad, including a numerical margin.}\label{FigResidualBounds}
\end{figure}

The nearest points on a jaw and the needle can shift as the jaw rotates [Fig.~\ref{FigResidualBounds}(a)]. Let $R$ be the greatest distance from any jaw vertex to the pivot axis. Every mesh triangle lies within this radius. A rotation of $\alpha$ radians moves each point by at most $R\alpha$~\cite{Ref36}. The same bound holds for the change in minimum clearance.

For a residual interval of half-width $\alpha$, the clearance at either jaw differs from its midpoint value by at most $R\alpha$. We check this range against the 0.006--0.055~mm tolerance. An interval enters the certified inner bound if all closure conditions hold throughout. We exclude it from the outer bound $\mathcal{R}^{+}$ only if a necessary condition fails throughout. At S0, the nominal mean opening is 0.06320~rad. Requiring it to stay below 0.06321~rad lowers the upper endpoint from 1.530~mrad to about 10.001~\textmu{}rad [Fig.~\ref{FigResidualBounds}(b) and (c)].

\refstepcounter{lemma}\label{LemCommonCommand}\textit{Lemma~\thelemma{} (Common correction).} Let $\mathcal{S}\left(H\right)$ index the closed bias intervals (cells) $\left[a_{i},b_{i}\right]$ consistent with history $H$. For nonempty $\mathcal{S}\left(H\right)$, the commands that keep the residual in a band $\left[L,U\right]\subseteq \mathcal{R}$ for every such bias form $\mathcal{C}^{-}\left(H\right)$, where
\begin{equation}
\label{EqCommonCommand}
\begin{gathered}
  \mathcal{C}_{i}^{-}=\left[b_{i}-U+s,a_{i}-L-s\right]\cap \mathcal{C}, \\
  \mathcal{C}^{-}\left(H\right)=\bigcap\limits_{i\in \mathcal{S}\left(H\right)} \mathcal{C}_{i}^{-}.
\end{gathered}
\end{equation}

\hspace*{1em}\textit{Proof.} The two extreme residuals in \eqref{EqResidual} must satisfy $a_{i}-c-s\geq L$ and $b_{i}-c+s\leq U$. Solving for $c$ gives the certified command interval $\mathcal{C}_{i}^{-}$ for cell $i$. Intersecting these intervals yields \eqref{EqCommonCommand}.\nobreak\hfill\hspace*{.25em}\ensuremath{\square}

If the realized correction is limited to $\left[p,q\right]$, we also require $c\in \left[p+s,q-s\right]$. In Fig.~\ref{FigHandover}(b), $s=0$ and angles are in milliradians. The S0 band $\left[-3,0.009\right]$ maps cells $\left[1,2\right]$ and $\left[2,3\right]$ to command intervals $\left[1.991,4\right]$ and $\left[2.991,5\right]$. The midpoint of their intersection $\left[2.991,4\right]$ gives the command of 3.4955~mrad.

If the cells cover the true bias, every command in $\mathcal{C}^{-}\left(H\right)$ satisfies \eqref{EqResidual}. When the inner intersection is empty, we test the outer bounds for incompatibility. Since \eqref{EqResidual} includes $\eta =0$, all feasible commands lie in $\mathcal{A}^{+}\left(u\right)=\left(u-\mathcal{R}^{+}\right)\cap \mathcal{C}$, possibly a union of intervals. Disjoint outer sets exclude a common correction [Fig.~\ref{FigHandover}(c)].

\subsection{Consistent Observation Histories}

\begin{figure}[!t]
\centering
\includegraphics{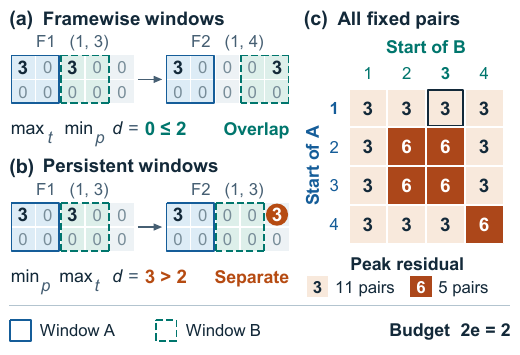}
\caption{Integer distances in two frames. Each explanation has a 2~\ensuremath{\times}~2 window and a unit budget. In frame $t$, $d$ sums the entries outside both windows for the pair $p$ of starting columns. (a) Moving B hides all discrepancies. (b) Fixed windows cover at most two of columns 1, 3, and 5. (c) Peak uncovered sums for all fixed pairs. The outline marks (b).}\label{FigPersistentWindows}
\end{figure}

In Fig.~\ref{FigPersistentWindows}(a), windows A and B mark potentially corrupted pixels. Moving B one column right hides a discrepancy that remains visible in the second frame when both windows stay fixed [Fig.~\ref{FigPersistentWindows}(b)]. Each explanation retains its own bias cell $i$, registration shift $\delta \in \left\{-1,0,1\right\}^{2}$ in pixels, and 2~\ensuremath{\times}~2 window $B$ of corrupted pixels throughout the history. Colors inside the window are unrestricted~\cite{Ref37}.

\looseness=1
Let $\mathcal{D}\left(H\right)$ index the delivered frames. For frame $f$, we align the templates for its view and phase using $\delta$. At pixel $x$, channel extrema over registered samples in cell $i$ define an integer RGB box $\mathcal{B}_{i,f}^{\delta}\left(x\right)$. For channels that vary across the bias grid, we expand each end by one level and clip to $\left[0,255\right]$.

\looseness=1
The distance $d_{1}$ from the observed color $y_{f}\left(x\right)$ to the box is the minimum sum of absolute channel differences. On the 62~\ensuremath{\times}~62 interior, we sum these distances outside each candidate window. The per-frame integer budget $e$ defines the admissible window positions $K_{H}\left(i,\delta \right)$ for~cell~$i$~and~shift~$\delta$.
\begin{equation}
\label{EqHistory}
\begin{gathered}
  d_{i,f}^{\delta}\left(x\right)=d_{1}\left(y_{f}\left(x\right),\mathcal{B}_{i,f}^{\delta}\left(x\right)\right), \\
  K_{H}\left(i,\delta \right)=\bigcap\limits_{f\in \mathcal{D}\left(H\right)} \left\{B\mid \sum\limits_{x\notin B} d_{i,f}^{\delta}\left(x\right)\leq e\right\}.
\end{gathered}
\end{equation}

Cell $i$ survives in $\mathcal{S}\left(H\right)$ exactly when some shift leaves $K_{H}\left(i,\delta \right)$ nonempty. If no cell survives, the controller withholds correction. We calibrated $e$ on images sampled between bias grid points using the known shifts and excluding only corrupted pixels. The largest per-frame sums set $e$ to 231 for S and 356 for P.

\subsection{Separating Conflicting Actions}

Which views guarantee a common certified correction? Fix a history $H$ and a nonempty exposure sequence $P$ whose images arrive in time for correction. The model permits independent choices of colors within the boxes and errors within budget $e$ across frames. Each explanation retains its shift and window from \eqref{EqHistory}.

\begin{figure*}[!b]
\centering
\includegraphics{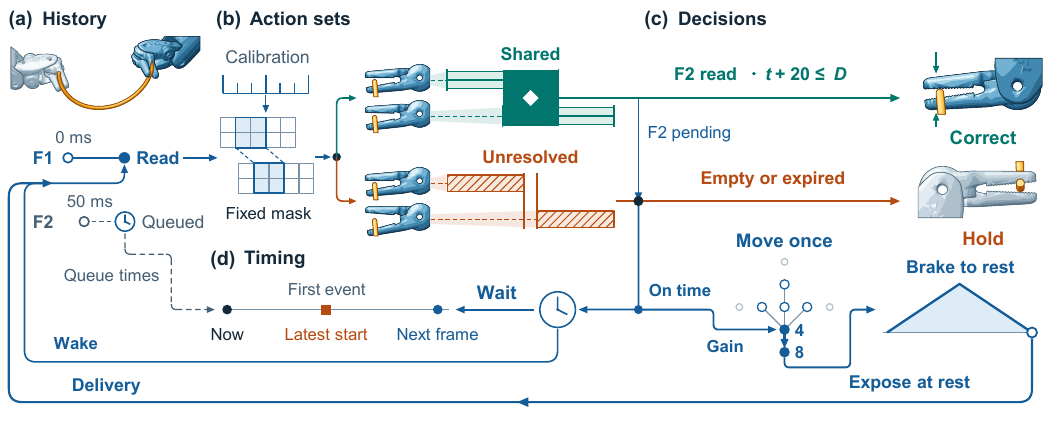}
\caption{Control with at most one endoscope move. (a) The first frame (F1) has arrived and the second (F2) is pending. (b) The bands illustrate separate histories from Fig.~\ref{FigHandover}. The sketches magnify bias 20\ensuremath{\times}. (c) Correction requires F2 and 20~ms for transmission. Hold leaves the needle with the donor. (d) Wake triggers a decision. Delivery adds a frame acquired at rest. Motion may precede F1 delivery.}\label{FigCommonControl}
\end{figure*}

For surviving cells $i$ and $j$, fix shifts $\delta$ and $\gamma$. Let $D_{ij,f}^{\delta ,\gamma}\left(x\right)$ denote the minimum sum of absolute channel differences between their boxes at pixel $x$ in frame $f$. We sum these distances outside the two windows $B$ and $B^{\prime}$, take the peak over $P$, then minimize over all surviving shifts and windows. The resulting separation score is
\begin{equation}
\label{EqSeparation}
G_{ij}\left(P\mid H\right)=\min\limits_{\substack{\delta ,\gamma\\B\in K_{H}\left(i,\delta \right)\\B^{\prime}\in K_{H}\left(j,\gamma \right)}}\,\max\limits_{f\in P}\,\sum\limits_{x\notin B\cup B^{\prime}} D_{ij,f}^{\delta ,\gamma}\left(x\right).
\end{equation}

\refstepcounter{theorem}\label{ThmSeparation}\textit{Theorem~\thetheorem{} (Separation over a fixed sequence).} Cells $i$ and $j$ can explain the same images throughout $P$ if and only if $G_{ij}\left(P\mid H\right)\leq 2e$. Suppose each surviving cell has a nonempty interval $\mathcal{C}_{i}^{-}$. Then the intersection in \eqref{EqCommonCommand} is nonempty after every admissible image sequence if and only if $G_{ij}>2e$ for every pair with $\mathcal{C}_{i}^{-}\cap \mathcal{C}_{j}^{-}=\emptyset$.

\pagebreak[2]
\hspace*{1em}\textit{Proof.} For a common image, the triangle inequality bounds the sum outside both windows by the combined errors, at most $2e$. The same shifts and windows work in every frame, so \eqref{EqSeparation} gives $G_{ij}\leq 2e$.

Conversely, fix a minimizing choice in \eqref{EqSeparation} with $G_{ij}\leq 2e$. In each frame, use the other cell's prediction at pixels covered by exactly one window. Any color works in the overlap. At each remaining pixel, select a nearest pair of colors from the two boxes. Stacking the colors gives two integer vectors at $L_{1}$ distance $d\leq 2e$. Take $\left\lfloor d/2\right\rfloor$ unit steps along a shortest lattice path between them. The resulting image has an error of at most $\left\lfloor d/2\right\rfloor$ for one cell and $\left\lceil d/2\right\rceil$ for the other, both within budget.

If two cells with disjoint certified intervals survive the same sequence, the intersection is empty. Conversely, separating every such pair leaves intervals that intersect pairwise. Their largest lower endpoint belongs to every interval.\nobreak\hfill\hspace*{.25em}\ensuremath{\square}

In Fig.~\ref{FigPersistentWindows}(c), the smallest peak over 16 pairs of fixed window positions is 3, above the combined budget of 2. Reselecting windows in each frame gives 0.

\subsection{Limits of Fixed-View Policies}

Theorem~\ref{ThmSeparation} uses the 62~\ensuremath{\times}~62 interior. We bound fixed-view performance using complete stationary histories, including border pixels and all other signals in Section~III-B. Each constructed world retains its image error field across views within a phase. In Fig.~\ref{FigHandover}(c), both 64~\ensuremath{\times}~64 crops match across worlds, including the borders. All other available signals agree, yet the actual biases give disjoint outer command sets.

\refstepcounter{corollary}\label{CorFixedView}\textit{Corollary~\thecorollary{} (Fixed-view bounds).} Among $n$ worlds at view $k$, select $m_{k}$ disjoint pairs with identical stationary histories and incompatible corrections. Let $N_{\mathrm{pass}}\left(k\right)$ count completed handovers under a fixed-view policy. Write $N_{\mathrm{pass}}^{0}\left(k\right)$ for the count when every authorization must be correct. Then
\begin{equation}
\label{EqFixedView}
N_{\mathrm{pass}}\left(k\right)\leq n-m_{k},\quad N_{\mathrm{pass}}^{0}\left(k\right)\leq n-2m_{k}.
\end{equation}

\hspace*{1em}\textit{Proof.} A fixed-view policy makes the same decision in both worlds. One command can succeed in at most one of them. To avoid an incorrect authorization, the policy must withhold correction in both. Summing over disjoint pairs gives~\eqref{EqFixedView}.\nobreak\hfill\hspace*{.25em}\ensuremath{\square}

With free prepositioning, replacing $m_{k}$ by $\min_{k}\,m_{k}$ gives the largest bound over views. The pairs may differ by view.

Fig.~\ref{FigCommonControl}(a)--(c) shows how the controller uses delivered images to authorize correction or leave the needle with the donor. At the last opportunity to start a useful move [Fig.~\ref{FigCommonControl}(d)], other worlds may still share the conflicting pair's history.

\section{Endoscope Motion Under Delayed Feedback}

\subsection{Last Useful Start Time}

\begin{figure*}[!t]
\centering
\includegraphics{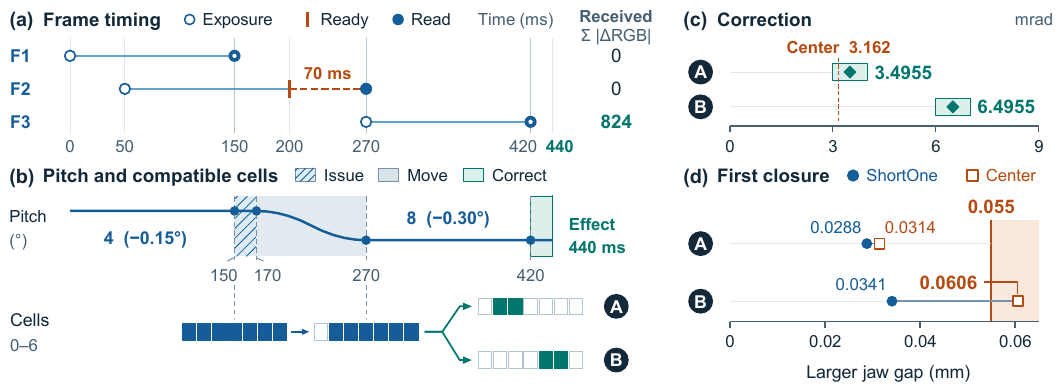}
\caption{Curved-needle handover at S0 from view~4 with $e=231$ and a 440-ms deadline. Opening biases are 1.667~mrad (A) and 5.333~mrad (B). (a) Absolute RGB differences between corresponding received crops sum to 0, 0, and 824. (b) Filled cells remain consistent after each read. (c) Corrections take effect at 440~ms for ShortOne and at 220~ms for Center, a fixed-view policy targeting the midpoint of the certified residual band. (d) Larger jaw gap at first closure, ten ticks later. Both ShortOne runs completed the full task.}\label{FigDelayedFrames}
\end{figure*}

In Fig.~\ref{FigDelayedFrames}(a), F2 is ready at 200~ms, but the controller reads it at 270~ms. The two exposures at view~4 end at 0 and 50~ms. On reading F1 at 150~ms, our one-move policy (ShortOne) commands a move to view~8 [Fig.~\ref{FigDelayedFrames}(b)]. The pulse starts at 170~ms and lasts 100~ms. At the new view, the camera captures F3 and the controller reads F2 after a 70-ms wait. Reading F3 at 420~ms leaves exactly 20~ms for the correction to take effect.

Let $t$ be the move decision time, $b$ the transmission time per command, $m$ the motion duration, and $d$ the image transmission delay. The serial processor finishes preceding frames at $T$ and takes $C$ per frame. We round the new frame's completion time up to a multiple of the tick duration $h$ and add the time to transmit the correction. The resulting deadline constraint is
\begin{equation}
\label{EqImageClock}
h\left\lceil \frac{\max \left(t+b+m+d,T\right)+C}{h}\right\rceil +b\leq D.
\end{equation}

The last useful start $\tau$ [Fig.~\ref{FigCommonControl}(d)] is the latest tick satisfying \eqref{EqImageClock} for a reachable view with sufficient braking margin and timely delivery of F2. With $h=10$, $b=20$, $m=d=100$, and $C=50$~ms, queuing adds no delay. A useful move commanded at the earliest decision time of 50~ms requires $D\geq 340$~ms. For such deadlines on the tick grid, $\tau =D-290$~ms. A deadline of at least 440~ms allows a useful move after reading F1, and 490~ms allows one after both frames.

\subsection{A Lower Bound on Required Motion}

At view $k$, let $W_{k}$ consist of the worlds in pairs with identical complete stationary histories and incompatible corrections (Corollary~\ref{CorFixedView}). Other worlds may share their history at $\tau$. Group $\mathit{\Omega}$ by the stationary histories through $\tau$, including images delivered on that tick. In the resulting partition $\mathcal{P}_{k}\left(\tau \right)$, the union of all classes $B$ intersecting $W_{k}$ is
\begin{equation}
\label{EqMotionSet}
U_{k}\left(\tau \right)=\bigcup\limits_{\substack{B\in \mathcal{P}_{k}\left(\tau \right)\\B\cap W_{k}\ne \emptyset}} B.
\end{equation}

\refstepcounter{theorem}\label{ThmMotion}\textit{Theorem~\thetheorem{} (Required motion).} On a finite graph of settled views, a causal policy completing every handover must commit to a move by $\tau$ in each world in $U_{k}\left(\tau \right)$. Let $\delta_{k}$ be the length of the shortest admissible nonzero move from $k$. The minimum cost $J^{*}$ in \eqref{EqCost} over such policies and starting views satisfies
\begin{equation}
\label{EqMotionBound}
J^{*}\geq \min\limits_{k}\left(F_{k}+\delta_{k}\sum\limits_{\omega \in U_{k}\left(\tau \right)} \pi_{\omega}\right).
\end{equation}

\hspace*{1em}\textit{Proof.} If the controller orders no move in either world of a conflicting pair by $\tau$, a new view arrives too late. Repeating an exposure at the same view and phase adds no information. Camera motion preserves the feasible corrections. The controller must make the same decision in both worlds and can complete at most one handover.

Consider the first move commanded in any class contributing to \eqref{EqMotionSet}. It occurs by $\tau$ because the class contains a conflicting pair. Until then, all members share the same history. They must commit to the same pulse, which runs to completion and costs at least $\delta_{k}$. Weighting these costs over disjoint classes, adding $F_{k}$, and minimizing over $k$ gives \eqref{EqMotionBound}.\nobreak\hfill\hspace*{.25em}\ensuremath{\square}

For a prescribed start, use its term in \eqref{EqMotionBound}. If $W_{k}=\emptyset$, the motion term vanishes. A conflict without a timely move rules out that start. For fixed $k$, $W_{k}$, and $\delta_{k}$, a new image reduces the bound only by separating worlds from all conflicting pairs. The reduction equals $\delta_{k}$ times the weight of worlds leaving $U_{k}$.

Suppose all worlds share the same initial information and $W_{k}\ne \emptyset$. A policy that irrevocably decides whether to move before reading any image must move in every world to complete all handovers. With free prepositioning and $n$ equally weighted worlds, the total angular travel $J_{\Sigma}$ satisfies
\begin{equation}
\label{EqPrecommit}
J_{\Sigma}=\sum\limits_{\omega \in \mathit{\Omega}} L_{\omega}\left(\mu ,k\right)\geq n\delta_{k}.
\end{equation}

For fixed $k$, \eqref{EqMotionBound} is tight if each required class can use one timely shortest move to complete every branch and all other classes can finish in place. A class of positive weight requiring a longer move makes the bound strict.

\subsection{An Executable One-Move Policy}

ShortOne permits at most one endoscope move per handover. With an image pending, it waits until delivery or $\tau$, whichever comes first [Fig.~\ref{FigCommonControl}(d)]. The policy can thus commit before F1 arrives. Algorithm~\ref{AlgShortOne} runs again after each wait or move. When the ECM stops, the camera acquires a new image and the controller reads any frames that became ready during motion. The pulse counts in \eqref{EqCost} even if the original images suffice.

\begin{figure}[!t]
\refstepcounter{procedure}\label{AlgShortOne}
\normalsize\raggedright
\hrule height .75pt\smallskip
\textbf{Algorithm~\theprocedure}\enspace One-move viewing under delayed observations\par
\smallskip\hrule height .4pt\smallskip
\DataLine{Input}{$t$, $D$, view, remaining travel, move flag, timing parameters, calibration, history $H$ and pending exposure metadata.}
\DataLine{Output}{Correct, Hold, Wait until a tick, or Move to a view.}
\StepLine{1}{Read newly available frames. Update $H$ and apply \eqref{EqHistory}.}
\StepLine{2}{\textbf{if} F2 has been read \textbf{then}}
\StepLine{3}{\quad \textbf{if} $\mathcal{S}\left(H\right)=\emptyset$ \textbf{then return} Hold}
\StepLine{4}{\quad \textbf{if} $t+b\leq D$ and $\mathcal{C}^{-}\left(H\right)\ne \emptyset$ in \eqref{EqCommonCommand} \textbf{then}}
\StepLine{5}{\quad \quad \textbf{return} Correct(0 if certified, else midpoint of $\mathcal{C}^{-}\left(H\right)$)}
\StepLine{6}{\textbf{if} $t\geq D-b$ \textbf{then return} Hold}
\StepLine{7}{Set $t_{w}$ to $D-b$ or the next delivery time, if earlier.}
\StepLine{8}{Find the latest admissible start $\tau$ from \eqref{EqImageClock}.}
\StepLine{9}{\textbf{if} move used or no start remains \textbf{then return} Wait($t_{w}$)}
\StepLine{10}{\textbf{if} frame pending and $t<\tau$ \textbf{then return} Wait($\min \left(t_{w},\tau \right)$)}
\StepLine{11}{Rank timely, stoppable moves improving any pair's score.}
\StepLine{12}{\textbf{if} any qualify \textbf{then return} Move(best view), \textbf{else}~Wait($t_{w}$)}
\smallskip\hrule height .75pt
\end{figure}

For each surviving pair with disjoint intervals in \eqref{EqCommonCommand}, we use phase and view to score pending and candidate frames that can arrive in time. We wait for a unique registration shift in \eqref{EqHistory} unless calibration guarantees that F1 will determine it. On the 60~\ensuremath{\times}~60 region common to all shifts, we subtract the largest sum covered by two windows from the total box distance. We remove only one window if the history fixes it across all explanations. Allowing the windows to vary across frames bounds \eqref{EqSeparation} from below. We cap the peak remaining sum at $2e+1$.

A move must improve at least one score over waiting. ShortOne minimizes the number of scores at or below $2e$, then travel. Among moves certified to separate all pairs, it selects the shortest. Ties favor the lexicographically largest ascending score vector, then the lowest view index. For partial separation, the alternative policy LatestOne ranks the vectors first and breaks ties by travel. Only delivered images enter the correction test.

An update checks up to 26 cells in S or 18 in P, nine shifts, and $61^{2}$ window positions per shift. Each eligible edge requires one score per remaining pair. Offline, we evaluate \eqref{EqSeparation} over surviving window pairs. A reference tree minimizes travel using each world's observation map and command interval, branching on delivered images.

\subsection{One Revision Across Two Transfers}

Suppose the controller can revise its trajectory once across two successive ring transfers. A revision on the first ring fixes the endoscope path for the second. How much travel does that commitment require? Yaw and pitch vary continuously from zero, and travel includes the approach and the transition between rings.

After lifting each ring, the donor withdraws it by a short (S) or long (L) distance. The controller may know each distance before its withdrawal begins, but the second distance remains unknown throughout the first withdrawal. We fix a default trajectory before either distance is revealed. Following it preserves the option to revise. A change in speed, path, or stopping time in response to feedback uses the revision and fixes the remaining trajectory.

Let $\boldsymbol{z}_{1}$ and $\boldsymbol{z}_{2}$ denote the yaw--pitch vectors at the ends of the two withdrawals. Each must keep the ring and gripper jaws within the prescribed image margins. Projecting the two displacements onto unit vectors $\boldsymbol{a}$ and $\boldsymbol{b}$ bounds the total angular travel $L_{\mathrm{path}}$ from below
\begin{equation}
\label{EqProjection}
\begin{aligned}
  L_{\mathrm{path}}&\geq \boldsymbol{a}^{\top}\boldsymbol{z}_{1}+\boldsymbol{b}^{\top}\left(\boldsymbol{z}_{2}-\boldsymbol{z}_{1}\right) \\
  &=\left(\boldsymbol{a}-\boldsymbol{b}\right)^{\top}\boldsymbol{z}_{1}+\boldsymbol{b}^{\top}\boldsymbol{z}_{2}.
\end{aligned}
\end{equation}

For type $X\in \left\{\mathrm{S},\mathrm{L}\right\}$, let $\ell_{1X}$ and $\ell_{2X}$ bound the two terms in the last line of \eqref{EqProjection} from below over their respective viewing regions. Assume $\mathit{\Delta}_{i}=\ell_{i\mathrm{L}}-\ell_{i\mathrm{S}}>0$ for $i=1,2$. Assign weights $w_{XY}$ to SS, SL, LS, and LL, where $X$ and $Y$ denote successive withdrawal types. The weights are nonnegative and sum to one. Set $p=w_{\mathrm{SS}}+w_{\mathrm{SL}}$, the weight of a short first withdrawal, and let $\overline{L}_{0}$ be the weighted mean of $\ell_{1X}+\ell_{2Y}$.

\refstepcounter{proposition}\label{PropOneRevision}\textit{Proposition~\theproposition{} (One trajectory revision).} Let $L_{\mathrm{once}}$ denote the travel of a policy that completes both transfers in all four worlds with at most one revision. Its expectation under the weights $w$ satisfies
\begin{equation}
\label{EqOneRevision}
\mathbb{E}_{w}L_{\mathrm{once}}\geq \overline{L}_{0}+\min \left\{p\mathit{\Delta}_{1},w_{\mathrm{SS}}\mathit{\Delta}_{2},w_{\mathrm{LS}}\mathit{\Delta}_{2}\right\}.
\end{equation}

\hspace*{1em}\textit{Proof.} If both first withdrawals follow the default plan, the shared $\boldsymbol{z}_{1}$ must accommodate a long withdrawal. This adds at least $p\mathit{\Delta}_{1}$ to the weighted bound. If the controller revises for a short first withdrawal, SS and SL share the remaining trajectory. Their common $\boldsymbol{z}_{2}$ must accommodate the long second withdrawal, adding at least $w_{\mathrm{SS}}\mathit{\Delta}_{2}$. Revising for a long first withdrawal similarly adds at least $w_{\mathrm{LS}}\mathit{\Delta}_{2}$ for LS and LL. When both branches revise, these penalties add.\nobreak\hfill\hspace*{.25em}\ensuremath{\square}

The chosen projections give $\mathit{\Delta}_{1}\geq \mathit{\Delta}_{2}$ in both layouts. Since $p\geq w_{\mathrm{SS}}$, the last two terms determine the minimum in \eqref{EqOneRevision}. We compare this bound with measured mean travel under feedback at both transfers.

\section{Closed-Loop Simulation Results}

\subsection{Evaluation Protocol}

We evaluated the feasibility criterion in 50 handovers across ten layouts spanning all four tasks (Table~S1). For the main comparisons (Table~\ref{TabProtocol}), we calibrated nine views in each of six additional layouts, four for curved-needle handover (S0--S3) and two for peg transfer (P0--P1). All six met the joint, clearance, and grasp constraints. CoppeliaSim rendered each image at the measured ECM pose. Visual policies used the information specified in Section~III-B. We applied each correction to the simulated receiver and checked grasp geometry from measured joint positions.

The 96 routine handovers combined four biases, two assigned views, and two imaging conditions per layout at a 530-ms deadline. We used clean images and shifted images with a fixed corrupted patch. At the true shifts and patch locations, the largest sums in \eqref{EqHistory} were 174 for curved needles and 102 for peg transfer. Both fell within the respective budgets of 231 and 356 calibrated on separate development layouts.

We constructed fixed-view tests from bias pairs with disjoint outer command sets. The received crops matched across each pair in both phases at the selected view. We fixed each world's disturbances before testing and reused them across views and policies within each phase. Separate constructions yielded 64 worlds at $e=231$ and 68 at $e=255$.

\begin{table}[!t]
\caption{Evaluation Tasks and Conditions}\label{TabProtocol}
\begingroup\centering
\footnotesize
\setlength{\tabcolsep}{1.3pt}
\renewcommand{\arraystretch}{1.15}
\begin{tabular*}{\linewidth}{@{\extracolsep{\fill}}lccl@{}}
\hline
\textbf{Test} & \textbf{Layouts} & \textbf{Cases} & \textbf{Conditions} \\
\hline
Routine & 4 S + 2 P & 96 & {\renewcommand{\arraystretch}{1.02}\begin{tabular}[c]{@{}l@{}}Bias, view, imaging\\530 ms\end{tabular}} \\[1.8pt]
Fixed views & 4 S & 64 / 68 & {\renewcommand{\arraystretch}{1.02}\begin{tabular}[c]{@{}l@{}}9 views, 3 deadlines\\8 deadlines offline\end{tabular}} \\[1.8pt]
Mounting & 2 S + 2 P & 4 \ensuremath{\times} 6 & {\renewcommand{\arraystretch}{1.02}\begin{tabular}[c]{@{}l@{}}3 offsets, 2 image\\conditions\end{tabular}} \\[1.8pt]
Execution & 2 S + 1 P & 3 \ensuremath{\times} 6 & {\renewcommand{\arraystretch}{1.02}\begin{tabular}[c]{@{}l@{}}3 biases, both\\error signs\end{tabular}} \\[1.8pt]
Two rings & 2 orders & 2 \ensuremath{\times} 4 & {\renewcommand{\arraystretch}{1.02}\begin{tabular}[c]{@{}l@{}}Entry, feedback,\\delivery time\end{tabular}} \\
\hline
\end{tabular*}
\par\endgroup\smallskip
\normalfont\footnotesize\noindent S denotes curved-needle handover and P denotes peg transfer. Layouts recur across tests. Fixed-view counts refer to the calibrated budget $e=231$ and the reference budget of 255, respectively. Each ring order has four worlds per setting.\par
\end{table}

A local pass required the command to take effect by $D$. After ten ticks of relative correction, the grasp had to meet the geometric criteria at first closure and for 20 settling ticks. For routine and constructed needle handovers, settling included a prescribed return to nominal opening. We distinguished incorrect authorizations (failed correction or first closure) from withheld commands and scored full task completion on prespecified subsets.

\subsection{Fixed Views and First Closure}

Static kept the endoscope still and selected a correction from \eqref{EqCommonCommand} whenever the intersection was nonempty. In the four-task study, Static passed 46 of 50 handovers at the assigned views. All four cases in which it withheld correction involved curved needles. In each case, the Joint policy used an image from a new view to identify a common correction.

In 33 of the 96 routine handovers, Static passed with a nonzero correction shared by multiple surviving cells [Fig.~\ref{FigHandover}(b)]. At layout~S1 with $e=231$, it also passed all 16 constructed handovers from view~8.

\begin{figure}[!t]
\centering
\includegraphics{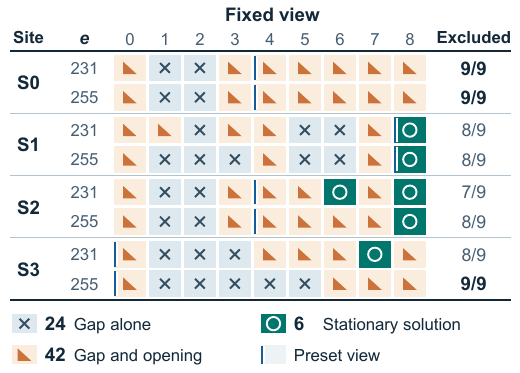}
\caption{Fixed views for curved-needle handover. Each row uses the worlds constructed for one layout and budget. Crosses mark conflicts established by jaw gaps alone. Triangles also require the opening limit. Different views may have different conflicting pairs. Circles indicate stationary solutions for the finite set. A blue bar marks the initial view selected from calibration.}\label{FigFixedViews}
\end{figure}

Four layouts, two error budgets, and nine views gave 72 fixed-view tests (Fig.~\ref{FigFixedViews}). In 66 tests we identified a pair with identical stationary histories and incompatible corrections. The reference tree supplied stationary solutions for the other six. Each of the nine views left a conflicting pair at S0 under both budgets and at S3 under $e=255$.

For the 18 worlds at S0 with $e=231$, \eqref{EqFixedView} limits any fixed-view policy to 17 passes, or 16 if every authorization must be correct. Both bounds were tight at view~4 with a 440-ms deadline. Center estimated the bias from the closest registered template and targeted the midpoint of the inner residual band. It passed 17 handovers and issued one incorrect command. Static passed 16 and withheld correction in both members of the pair. From that same view, ShortOne completed all 18, exceeding both fixed-view bounds.

Center and ShortOne differed at first closure in world B [Fig.~\ref{FigDelayedFrames}(c) and (d)]. The two initial crops matched across A and B. Center issued the same correction in both, leaving a 0.0606-mm gap in B, above the 0.055-mm limit. After the move to view~8, the absolute RGB differences between the two crops summed to 824. ShortOne issued 3.4955~mrad in A and 6.4955~mrad in B, and both runs completed the full task.

In an offline check, raising the opening allowance above nominal from 0.01 to 0.20~mrad preserved all 66 exclusions. Jaw gaps alone excluded 24 pairs, covering at most five views in any row (Table~S2).

\subsection{Required and Realized Motion}

\begin{figure*}[!t]
\centering
\includegraphics{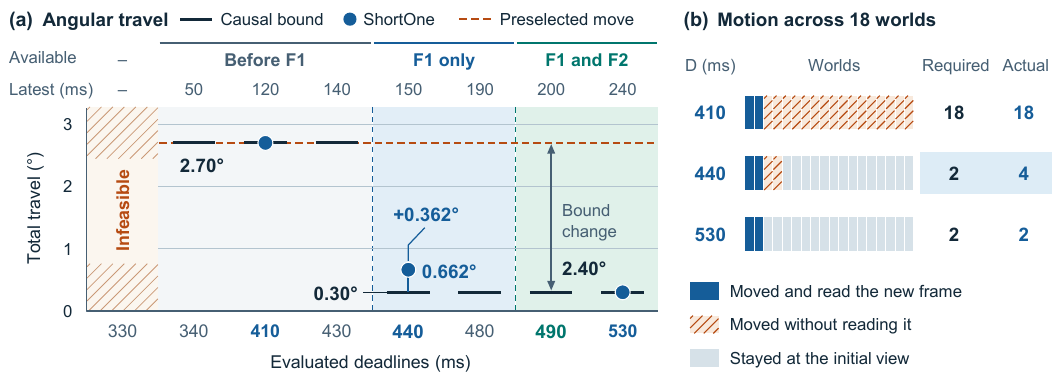}
\caption{Total travel over 18 worlds at S0 from view~4 with $e=231$. (a) For each tested deadline, Latest gives the last useful start and Available lists the frames delivered by then. Black bars show the bound in \eqref{EqMotionBound} multiplied by 18 for equal weights. The dashed line assumes commitment before F1. Dots mark closed-loop trials. (b) Rows group worlds by motion and use of the new frame. The order of worlds can change between rows.}\label{FigMotionCosts}
\end{figure*}

With a 410-ms deadline, ShortOne read the frame from the new view in two of the 18 worlds at S0. Why did it move in all 18 [Fig.~\ref{FigMotionCosts}(b)]? The last useful start was 120~ms, 30~ms before F1 arrived. All 18 worlds still shared the same history. By Theorem~\ref{ThmMotion}, completing the set required at least 0.15\textdegree{} of travel in each world. ShortOne attained the resulting total of 2.70\textdegree{}.

Extending the deadline to 440~ms brought the last useful start to 150~ms, exactly when F1 arrived. With the same image delay, F1 now separated 16 worlds from the pair. The travel bound fell by 2.40\textdegree{} to 0.30\textdegree{} [Fig.~\ref{FigMotionCosts}(a)]. By \eqref{EqPrecommit}, policies that decided whether to move before F1 still needed at least 2.70\textdegree{} to complete all 18.

ShortOne completed all 18 with four moves totaling 0.662\textdegree{}. The two moves outside the pair accounted for the 0.362\textdegree{} difference between measured travel and the bound. Both started at view~4, one ending at view~8 (0.150\textdegree{}) and the other at view~2 (0.212\textdegree{}). The original images sufficed for both corrections to take effect at 290~ms. At a 530-ms deadline, ShortOne awaited F2 and attained the unchanged 0.30\textdegree{} bound.

Across 72 starting conditions and eight deadlines, the bound matched the reference tree's minimum travel in all 510 feasible problems out of 576. In closed-loop tests at three deadlines, ShortOne attained the bound for the prescribed initial view in 11 of 24 settings (Fig.~S2). At S1 with $e=231$ and a 410-ms deadline, the tree found a stationary solution at view~8. ShortOne moved before F1 in all 16 worlds, traveling 4.80\textdegree{} in total, and chose every correction from the original images.

At the prescribed views in Table~\ref{TabConstructed}, three of the four layouts each had one conflicting pair. Center and Static attained the corresponding fixed-view limits of 61 and 58 passes. All three incorrect commands from Center left a jaw gap above the 0.055-mm limit.

\begin{table}[!b]
\caption{Constructed Handovers at a 440-ms Deadline}\label{TabConstructed}
\begingroup\centering
\footnotesize
\setlength{\tabcolsep}{0.8pt}
\renewcommand{\arraystretch}{1.15}
\begin{tabular*}{\linewidth}{@{\extracolsep{\fill}}lcccccc@{}}
\hline
\textbf{Method} & {\renewcommand{\arraystretch}{1.02}\begin{tabular}[c]{@{}c@{}}\textbf{Pass}\\\textbf{/64}\end{tabular}} & \textbf{Err.} & \textbf{Move} & \textbf{Read} & {\renewcommand{\arraystretch}{1.02}\begin{tabular}[c]{@{}c@{}}\textbf{Travel}\\\textbf{(\textdegree{})}\end{tabular}} & {\renewcommand{\arraystretch}{1.02}\begin{tabular}[c]{@{}c@{}}\textbf{Complete}\\\textbf{/8}\end{tabular}} \\
\hline
Center & 61 & 3 & 0 & 0 & 0.000 & 5 \\
Static & 58 & 0 & 0 & 0 & 0.000 & 2 \\
Reactive & 58 & 0 & 0 & 0 & 0.000 & 2 \\
Open & 64 & 0 & 64 & 6 & 17.100 & 8 \\
HEC\textdagger{} & 63 & 0 & 13 & 6 & 2.100 & 7 \\
VPC\textdagger{} & 64 & 0 & 48 & 6 & 9.600 & 8 \\
LatestOne & 64 & 0 & 11 & 6 & 2.312 & 8 \\
ActiveCenter & \textbf{61} & 3 & 11 & \textbf{0} & 2.162 & 5 \\
ShortOne & \textbf{64} & 0 & 11 & \textbf{6} & 2.162 & 8 \\
\hline
\end{tabular*}
\par\endgroup\smallskip
\normalfont\footnotesize\noindent At $e=231$, policies started at views 4, 8, 4, and 0 for S0--S3, respectively. Err. counts incorrect authorizations. Move counts worlds with motion. Read counts those in which the policy read a frame from the new view. Travel totals all 64 worlds. Complete counts successes in eight full tasks. Bold counts compare policies on identical paths.\par
\normalfont\footnotesize\noindent \textdagger{} We adapted hyperedge cutting (HEC)~\cite{Ref8} and deterministic visual predictive control (VPC)~\cite{Ref5} to the same view graph. HEC ranks views by expected reduction in hyperedge weight. VPC penalizes feature displacement from the image center and angular velocity under field-of-view constraints. Reactive waits for pending images. Open commits before F1.\par
\end{table}

{\looseness=-1 ActiveCenter combined ShortOne's view selection with Center's terminal rule. ActiveCenter and ShortOne made the same 11 moves at the same times, totaling 2.162\textdegree{}. The 139 pairs of corresponding crops matched pixel for pixel. ActiveCenter acted on the original frames and passed 61 handovers. ShortOne waited for a new frame in six cases and passed all 64. We replayed those six decisions at 420~ms, keeping the preceding trajectories fixed. When we omitted the new frame, ShortOne withheld correction in all six cases (Table~S6).\par}

After we removed the disturbances in eight matched local trials, Center passed all eight and ShortOne passed five. In one S2 trial, moving from view~4 to view~8 left one possible bias cell with the disturbances present and four with clean images.

\subsection{What the Second Frame Resolves}

At S3 with $e=255$, ShortOne passed all 18 handovers at both 440 and 530~ms. It moved from view~0 to view~7 in the same two worlds and traveled 0.60\textdegree{} in total at each deadline. Waiting for F2 changed which bias cells view~7 had to distinguish.

\begin{figure}[!b]
\centering
\includegraphics{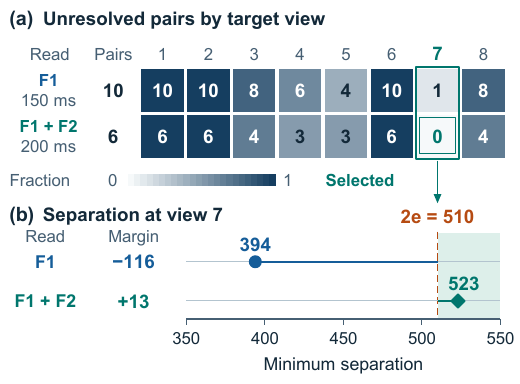}
\caption{Offline test of Theorem~\ref{ThmSeparation} at S3 from view~0 with $e=255$. (a) Unresolved pairs among ten after F1 (440-ms deadline) and six after F2 (530-ms deadline). Shading gives the fraction in each row. (b) Margin is the minimum separation at view~7 minus $2e$. A positive margin guarantees separation of every remaining pair.}\label{FigSecondFrame}
\end{figure}

We evaluated \eqref{EqSeparation} offline using the history at each decision tick (Fig.~\ref{FigSecondFrame}). At 150~ms, the controller had read F1. With the contents of F2 and the proposed frame still unknown, every candidate view left at least one pair unresolved. At view~7, bias cells 7 and 10 gave the minimum separation of 394, below $2e=510$.

\begin{table*}[!b]
\caption{Routine Handovers at 530 ms and Prespecified Paired Comparisons}\label{TabRoutine}
\begingroup\centering
\footnotesize
\setlength{\tabcolsep}{1.8pt}
\renewcommand{\arraystretch}{1.15}
\begin{tabular*}{\linewidth}{@{\extracolsep{\fill}}lcccccccc@{}}
\hline
\textbf{Method} & \textbf{Pass /96} & \textbf{Incorrect} & \textbf{Withheld} & \textbf{Certified pass} & \textbf{Move} & \textbf{Read} & \textbf{Travel (\textdegree{})} & \textbf{Complete /12} \\
\hline
Fixed & 72 & 24 & 0 & 61 & 0 & 0 & 0.000 & 6 \\
Point & 80 & 16 & 0 & 38 & 0 & 0 & 0.000 & 12 \\
Center & \textbf{96} & 0 & 0 & \textbf{56} & 0 & 0 & 0.000 & 12 \\
ClassFirst & 36 & 0 & 60 & 36 & 0 & 0 & 0.000 & 7 \\
Static & \textbf{77} & 0 & 19 & \textbf{77} & 0 & 0 & 0.000 & 8 \\
HEC\textdagger{} & 85 & 0 & 11 & 85 & 19 & 19 & 2.912 & 10 \\
VPC\textdagger{} & 88 & 0 & 8 & 88 & 96 & 19 & 30.788 & 10 \\
LatestOne & 89 & 0 & 7 & 89 & 19 & 19 & 4.024 & 10 \\
ShortOne & 86 & 0 & 10 & 86 & 19 & 19 & 3.062 & 10 \\
\hline
\multicolumn{9}{@{}l}{\textbf{Free preset selected from calibration}} \\
\hline
Site & 88 & 0 & 8 & 88 & 0 & 0 & 0.000 & 10 \\
SiteShort & 92 & 0 & 4 & 92 & 8 & 8 & 1.200 & 11 \\
\hline
\end{tabular*}\par\nointerlineskip
\begin{tabular*}{\linewidth}{@{\extracolsep{\fill}}lcccc@{}}
\textbf{Paired contrast} & \textbf{Win / tie / loss} & \textbf{Difference (pp)} & \textbf{95\% interval (pp)} & \textbf{Holm} $p$ \\
\hline
Static \ensuremath{-} Center & 0 / 77 / 19 & \ensuremath{-}14.84 & [\ensuremath{-}20.31, \ensuremath{-}9.38] & 0.25 \\
ShortOne \ensuremath{-} LatestOne & 0 / 93 / 3 & \ensuremath{-}2.34 & [\ensuremath{-}4.69, 0.00] & 0.50 \\
\hline
\end{tabular*}
\par\endgroup\smallskip
\normalfont\footnotesize\noindent The first five methods hold the assigned view. Fixed uses a constant correction. Point keeps zero if the nearest template permits it and otherwise targets the band midpoint. ClassFirst requires all samples in the surviving cells to agree on uncorrected grasp feasibility before applying \eqref{EqCommonCommand}. Bold values compare passes and certified passes for identical inputs. A certified pass requires coverage of the true bias and a correction in \eqref{EqCommonCommand}. Move and Read follow Table~\ref{TabConstructed}. Travel totals all 96 cases. Complete counts full tasks in a subset of 12. \textdagger{} Adapted baselines.\par
\normalfont\footnotesize\noindent Pass-rate differences are first minus second in percentage points (pp). We paired 16 cases per layout, averaged layouts within each task, and weighted the two tasks equally. The 95\% intervals use the 2.5th and 97.5th percentiles of 20,000 bootstrap samples of layouts within tasks~\cite{Ref38}. Exact two-sided sign-flip tests assume exchangeable signs of layout differences~\cite{Ref39}. We report Holm-adjusted $p$-values for the two tests~\cite{Ref40}.\par
\end{table*}

At 200~ms, F2 eliminated bias cell 7 and the four pairs containing it. Scores for the six remaining pairs stayed fixed. Removing pair (7, 10) raised the minimum to 523 for cells 8 and 11. View 7 alone separated all six pairs. At that point the ECM was still at view~0 and had time for one useful move. Certifying a correction for every admissible next image therefore required 0.30\textdegree{} per world from this history. Both corrections took effect at 490~ms.

The reference tree distinguished the two listed worlds at view~1 for 0.15\textdegree{} each (Table~S3). At S0, view~8 separated the observed pair while leaving 7 of 10 cell pairs unresolved after F1 and 5 of 6 after F2.

\subsection{Routine Handovers and Execution Margins}

Given the same images, Center passed all 96 routine handovers and Static passed 77, withholding 19 commands (Table~\ref{TabRoutine}). Neither policy issued an incorrect command. To assess coverage of the possible biases, we applied \eqref{EqCommonCommand} retrospectively to each issued command. Both policies passed with certified corrections in 56 cases. In 21 others, both commands worked at the actual bias, but only Static's command covered every surviving cell.

From the assigned views, ShortOne passed nine more handovers than Static, all with curved needles. Both passed all 32 peg transfers. A stationary policy with a free preset chosen from calibration (Site) passed 88 handovers, two more than ShortOne from the assigned views. At that same preset, ShortOne (SiteShort) passed 92 handovers, gaining four over Site, all at S0.

ShortOne traveled 0.962\textdegree{} less than LatestOne and passed three fewer handovers. In one S1 trial, a 0.15\textdegree{} move to view~4 left four cells without a common certified correction. LatestOne moved 0.30\textdegree{} to view~7, leaving three cells that admitted one. The prespecified pass-rate differences were nonzero in four layouts for Static versus Center and two for ShortOne versus LatestOne.

In the mounting tests, three object positions relative to the donor produced identical joint histories within each layout. Each position required a distinct command from the three available. The joint-based point estimate yielded 8 passes in 24 trials. Images from a stationary endoscope resolved all 24, with or without joint readings (Table~\ref{TabMargins}).

\begin{table}[!t]
\caption{Sensor Access and Actuation Tolerance}\label{TabMargins}
\begingroup\centering
\footnotesize
\setlength{\tabcolsep}{1.7pt}
\renewcommand{\arraystretch}{1.15}
\begin{tabular*}{\linewidth}{@{\extracolsep{\fill}}lccc@{}}
\hline
\textbf{Method} & \textbf{Pass} & \textbf{Incorrect} & \textbf{Withheld} \\
\hline
\multicolumn{4}{@{}l}{\textbf{Mounting, 24 cases (three positions)}} \\
\hline
ProprioPoint & 8 & 16 & 0 \\
ProprioSet & 0 & 0 & 24 \\
Visual & 24 & 0 & 0 \\
Fusion & 24 & 0 & 0 \\
\hline
\multicolumn{4}{@{}l}{\textbf{Execution, 18 cases (S \ensuremath{\pm}500 \textmu{}rad, P \ensuremath{\pm}0.025 mm)}} \\
\hline
Fixed & 8 & 10 & 0 \\
Center & 18 & 0 & 0 \\
BaseAction & 12 & 0 & 6 \\
Reselect & 10 & 0 & 8 \\
Replan & 10 & 0 & 8 \\
\hline
\end{tabular*}
\par\endgroup\smallskip
\normalfont\footnotesize\noindent ProprioPoint resolves ties in favor of the nominal position. ProprioSet keeps all positions consistent with joint readings. Visual uses images, and Fusion adds joint readings. BaseAction retains the original interval. Reselect tightens it for execution error at the same view. Replan also allows motion.\par
\end{table}

We injected errors of \ensuremath{\pm}500~\textmu{}rad for needles and \ensuremath{\pm}0.025~mm for peg transfer, maintaining each error through first closure. Center passed all 18 trials and BaseAction passed 12. With intervals tightened for execution error, Reselect and Replan passed the same ten trials. Replan moved in six of the eight remaining trials and withheld correction in all eight.

For commands selected in the earlier experiments, we computed the largest symmetric execution error allowed by \eqref{EqCommonCommand}. Ten of 45 routine Static commands for needles had a margin of 4.5~\textmu{}rad. The six ShortOne commands based on new images in Table~\ref{TabConstructed} each had at least 504.5~\textmu{}rad.

\subsection{Feedback Across Two Ring Transfers}

\begin{figure*}[!t]
\centering
\includegraphics{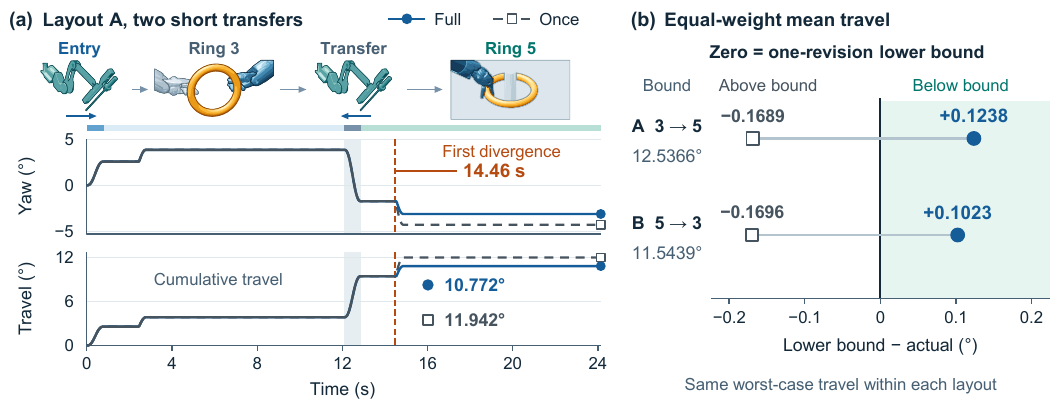}
\caption{Feedback across two ring transfers. (a) External views and measured trajectories for SS in layout~A. Arrows show the direction of yaw change. The vertical line marks the first difference in measured yaw. (b) The one-revision bound minus mean travel over four equally weighted worlds, including approach and transition. Both policies used the smallest entry angles allowing them to wait for the first image. Positive values indicate travel below the bound.}\label{FigTwoTransfers}
\end{figure*}

In layout~A, the donor made short withdrawals for ring~3 and then ring~5 (SS) [Fig.~\ref{FigTwoTransfers}(a)]. The one-revision policy (Once) and the policy with feedback at both transfers (Full) revised their trajectories for ring~3. During the 80-tick transition to ring~5, yaw decreased as travel accumulated. The yaw traces first diverged at 14.46~s. Having used its revision, Once continued to \ensuremath{-}4.269\textdegree{} to accommodate a long withdrawal. Full revised again and stopped at \ensuremath{-}3.099\textdegree{}.

Ring 5 came first in layout~B. In both layouts, the second withdrawal remained unknown through the first. Both policies started at zero yaw and pitch and completed all four worlds. With first-frame feedback and equal weights, Full's mean travel was 0.1238\textdegree{} below the one-revision bound in \eqref{EqOneRevision} for A and 0.1023\textdegree{} below it for B [Fig.~\ref{FigTwoTransfers}(b)]. All measured savings over Once came from SS, and the two policies had identical worst-case travel within each layout.

When we included the approach and transition, waiting at optimized entry angles and moving early from prescribed angles yielded the same travel. Under slower transmission, weaker braking, and a two-frame wait, Full's mean travel in B exceeded the bound (gap \ensuremath{-}0.0703\textdegree{}, Fig.~S4).

\section{Discussion and Conclusion}

Center completed all 96 routine handovers with the endoscope still. Each grasp tested a correction at the actual bias. Across all four tasks, certification requires the decision region~\cite{Ref8} of a single translation or jaw rotation to cover every compatible bias. At the calibrated image budget, Static certified a correction for every constructed handover at S1 using one preset. At S0, each fixed view left an indistinguishable pair with incompatible corrections. Tan et al.~\cite{Ref26} relate expected travel to the number of planning rounds. Within a handover, the effect of feedback depends on when it arrives. At S0, F1 separated 16 worlds from the pair in time to lower the travel bound (Fig.~\ref{FigMotionCosts}). At S3, F2 eliminated the last pair the selected view might leave unresolved, with no change in travel (Fig.~\ref{FigSecondFrame}). In both ring orders, a second revision shortened the path when both withdrawals were short.

Our calibrated simulations allowed one receiver correction and assessed grasp geometry at first closure and throughout settling. On hardware, joint readings may reveal the jaw opening~\cite{Ref41} while leaving the object's position uncertain~\cite{Ref18},~\cite{Ref42}. In the mounting tests, a fixed view distinguished three positions with identical joint histories (Table~\ref{TabMargins}). We would use joint readings and image registration errors to identify compatible biases, then tighten correction intervals by the measured tracking error. If that error exceeds the available margin even for a known bias, improving tracking takes priority. After measuring image and command delays and ECM motion and settling times, we would vary the deadline to test when waiting for F1 becomes feasible.

The endoscope can stay in place when one timely correction covers every compatible jaw opening. A fixed-view policy can complete at most one of two handovers with identical observation histories and incompatible corrections. To complete every handover, a causal policy must move in all cases still indistinguishable from such a pair at the last useful start. Each adds at least the shortest admissible move to total angular travel, even when the original images suffice for closure. The same image has an earlier deadline for averting motion than for guiding closure.

\end{document}